\documentclass[11pt,letterpaper]{article}
\usepackage[margin=1in]{geometry}
\usepackage{amsmath,amssymb,booktabs,graphicx,xcolor,tikz}
\usepackage{xeCJK}
\setCJKsansfont{FandolHei-Regular.otf}[BoldFont=FandolHei-Bold.otf]
\usepackage[font=small,labelfont=bf,labelsep=period]{caption}
\usepackage{placeins,hyperref}
\definecolor{ink}{HTML}{193954}
\definecolor{teal}{HTML}{006F68}
\definecolor{muted}{HTML}{566B79}
\definecolor{rust}{HTML}{B84213}
\hypersetup{unicode=true,colorlinks=true,linkcolor=ink,citecolor=teal,urlcolor=ink,
  hypertexnames=false,pdftitle={PA-Tree: Sparse CDF Distillation for Sampling-Aware Speculative Decoding}}
\newcommand{\eqmark}{\ensuremath{^{\ast}}}
\newcommand{\corrmark}{\ensuremath{^{\dagger}}}
\newcommand{\authorsEN}{Runping~Chen\eqmark\quad Zeyong~Cai\eqmark\quad Fengrui~Lei\quad Jianshe~Zhang\quad Sijie~Wang\\[2pt]
Zheng~Bian\quad Dabiao~Huang\quad Zhe~Liu\quad Yonghan~Dong\corrmark\quad Yaoyuan~Wang\corrmark}
\newcommand{\authorsZH}{陈润平\eqmark\hspace{.65em}蔡泽永\eqmark\hspace{.65em}雷丰瑞\hspace{.65em}张建设\hspace{.65em}王思洁\hspace{.65em}卞政\hspace{.65em}黄达彪\hspace{.65em}刘哲\hspace{.65em}董永汉\corrmark\hspace{.65em}王耀园\corrmark}
\newcommand{\paperauthors}{\bi{\normalsize\authorsEN}{\authorsZH}}
\newcommand{\affiliation}{\textbf{HUAWEI}}
\newcommand{\authornotes}{%
  \begingroup
  \renewcommand{\thefootnote}{\fnsymbol{footnote}}%
  \begin{NoHyper}%
  \footnotetext[1]{\bi{Equal contribution.}{共同第一作者。}}%
  \footnotetext[2]{\bi{Corresponding authors.}{通讯作者。}}%
  \end{NoHyper}%
  \endgroup}

\hypersetup{pdfauthor={Runping Chen, Zeyong Cai, Fengrui Lei, Jianshe Zhang, Sijie Wang, Zheng Bian, Dabiao Huang, Zhe Liu, Yonghan Dong, Yaoyuan Wang}}
\title{PA-Tree: Sparse CDF Distillation for Sampling-Aware Speculative Decoding}
\author{\paperauthors}
\date{}
\newif\ifcn
\newcommand{\bi}[2]{\ifcn #2\else #1\fi}
\newcommand{\tagid}[1]{\ifcn zh\else en\fi-#1}
\newcommand{\lab}[1]{\label{\tagid{#1}}}
\newcommand{\numref}[1]{\ref{\tagid{#1}}}
\newcommand{\enTitle}{PA-Tree: Sparse CDF Distillation\\for Sampling-Aware Speculative Decoding}
\newcommand{\zhTitle}{PA-Tree：基于稀疏 CDF 蒸馏的采样感知投机解码}
\newcommand{\heading}{%
  \begin{center}
  {\bi{\LARGE}{\Large}\bfseries\bi{\enTitle}{\zhTitle}\par}
  \ifx\paperauthors\empty\else\vspace{9pt}{\large\paperauthors\par}\fi
  \ifx\affiliation\empty\else\vspace{2pt}{\small\affiliation\par}\fi
  \end{center}\authornotes\vspace{2pt}}
\newcommand{\chainfig}{%
\begin{figure}[htbp]
\centering
\begin{tikzpicture}[x=1cm,y=1cm,edge/.style={draw=muted,thick},
  dot/.style={circle,minimum size=5.6mm,inner sep=0pt,font=\sffamily\small,fill=muted!13,text=ink},
  hit/.style={dot,fill=teal,text=white}]
\node[font=\small\bfseries] at (3,0.95){Native chain};
\node[font=\small\bfseries] at (10.2,0.95){Three leaves};
\draw[edge] (0,0)--(5.95,0);
\draw[edge] (7.6,0)--(9.8,0)--(11,.44)--(12.2,.44);
\draw[edge] (9.8,0)--(11,-.44);
\draw[edge] (7.6,0)--(8.7,-.73)--(9.8,-.73);
\foreach \i/\txt/\st in {0/h/dot,1/A/hit,2/B/hit,3/C/dot,4/D/dot,5/E/dot,6/F/dot,7/G/dot}
 \node[\st] at ({.85*\i},0){\txt};
\foreach \x/\y/\txt/\st in {7.6/0/h/dot,8.7/0/A/hit,9.8/0/B/hit,11/.44/C/dot,12.2/.44/D/dot,11/-.44/E/hit,8.7/-.73/F/dot,9.8/-.73/G/dot}
 \node[\st] at (\x,\y){\txt};
\node[font=\small] at (3,-1.34){Commit \textcolor{teal}{A B} + E};
\node[font=\small] at (10.2,-1.34){Commit \textcolor{teal}{A B E} + X};
\end{tikzpicture}
\caption{\bi{Both layouts use seven draft nodes. For target continuation A B E X, the chain misses at E. The tree spends a slot on E after A B, so the same round also yields X. Teal nodes match the target.}{两种结构都验证七个草稿节点。主模型依次生成 A B E X 时，单链在 E 处失配。树在 A B 后为 E 保留了一个位置，因而同一轮还能输出 X。绿色表示命中的草稿节点。}}\lab{fig:chain}
\end{figure}}
\newcommand{\gapfig}{%
\begin{figure}[htbp]\centering
\begin{tikzpicture}[x=10cm,y=.93cm,font=\small]
\foreach \y/\l/\r in {0/.53/.74,-1/.66/.87}{
 \fill[muted!12] (0,\y-.28) rectangle (1,\y+.28);
 \fill[ink] (.12,\y-.28) rectangle (.33,\y+.28);
 \fill[teal] (\l,\y-.28) rectangle (\r,\y+.28);
 \node[text=white] at (.225,\y){A};
 \node[text=white] at (\l+.055,\y){B};
 \foreach \x in {.06,.42,.94} \node[font=\footnotesize,text=muted] at (\x,\y){gap};
}
\node[left] at (0,0){Estimate};
\node[left] at (0,-1){Target};
\foreach \x in {0.53,0.74} \node[above,font=\footnotesize] at (\x,.28){\x};
\foreach \x in {0.66,0.87} \node[below,font=\footnotesize] at (\x,-1.28){\x};
\draw[rust,very thick] (.64,-1.27)--(.64,.73) node[above,font=\footnotesize]{$u{=}0.64$};
\end{tikzpicture}
\caption{\bi{Both rows give token B probability $0.21$. Moving $0.13$ of the omitted mass from after B to before B moves its left boundary past the draw. The two rows agree on candidate probabilities but disagree on whether B will be sampled.}{两行中 B 的概率都是 $0.21$。将 B 右侧间隙中的 $0.13$ 概率移到左侧，左端点便越过随机数 $0.64$。两行对候选概率的判断一致，对是否采到 B 的判断却相反。}}\lab{fig:cdf}
\end{figure}}
\newcommand{\fitfig}{%
\begin{figure}[htbp]\centering
\begin{tikzpicture}[font=\small,box/.style={fill=ink!6,rounded corners=1pt,align=center,minimum width=3.85cm,minimum height=1.04cm},arr/.style={->,thick,color=ink}]
\node[box] (data) at (0,0){Frozen drafter\\16 IDs and scores};
\node[box,fill=teal!13] (est) at (4.65,0){Token and gap MLPs\\33 predicted masses};
\node[box] (target) at (9.3,0){Frozen target\\33 teacher masses};
\node[box,minimum height=.76cm,minimum width=6.5cm,fill=ink,text=white] (loss) at (6.975,-1.53){Soft cross-entropy $+\,3\times$ CDF error};
\draw[arr] (data)--(est);
\draw[arr] (est.south)--(est.south |- loss.north);
\draw[arr] (target.south)--(target.south |- loss.north);
\end{tikzpicture}
\caption{\bi{Sparse CDF distillation at one verified parent. The drafter's token IDs define the same 33 bins for the prediction and the teacher label. Gradients update only the two MLPs.}{在一个已验证的父节点上进行稀疏 CDF 蒸馏。草稿候选的 ID 在预测侧和教师侧划分出相同的 33 项。只有两个 MLP 接收梯度。}}\lab{fig:fit}
\end{figure}}
\newcommand{\oneround}{%
\par\medskip\noindent
\begin{minipage}{\linewidth}
\small
\hrule\smallskip
\textbf{\bi{Algorithm 1. One round of PA-Tree}{算法 1\quad PA-Tree 的一轮解码}}\par
\smallskip\hrule\smallskip
\begin{tabular}{@{}r@{\hspace{.8em}}p{.93\linewidth}@{}}
1 & \bi{Read the draws for the next $D$ absolute positions without advancing the cursor.}{读取随后 $D$ 个绝对位置对应的随机数，暂不推进采样位置。}\\
2 & \bi{Run the drafter once. Keep $K$ candidates per position and their original ranks.}{运行一次草稿模型，每个位置保留 $K$ 个候选及其原始排名。}\\
3 & \bi{For each parent class, sort by token ID and compute intervals and base scores.}{对每类父状态按词表 ID 排序，估计采样区间并计算基础分。}\\
4 & \bi{Restore draft order. Apply both calibration tables from depth two onward if enabled.}{恢复草稿排名。启用校准时，从第二步起依次使用教师表与父状态校准表。}\\
5 & \bi{Solve Eq.~(\numref{eq:dp}) with $B_t$ nodes and at most $J$ leaves. Verify the selected tree in one target pass.}{按式~(\numref{eq:dp}) 选出含 $B_t$ 个节点、至多 $J$ 个叶子的树，主模型一次验证整棵树。}\\
6 & \bi{Sample from the target along matching children. Commit the matched prefix and the extra target token if allowed. Advance by the number committed.}{按主模型采样结果沿命中分支前进。提交匹配前缀和允许的补写 token，按实际输出长度推进采样位置。}
\end{tabular}
\smallskip\hrule
\end{minipage}\par\medskip}

\newcommand{\parentfig}{%
\begin{figure}[htbp]
\centering
\begin{tikzpicture}[x=1cm,y=1cm,font=\small,
  block/.style={rounded corners=1.6pt,inner sep=2pt,align=center,minimum height=.84cm},
  pathbox/.style={block,minimum width=3.55cm,draw=muted!50,fill=muted!5},
  teach/.style={block,minimum width=4cm,fill=ink!7,draw=ink!40},
  online/.style={block,minimum width=4cm,fill=teal!7,draw=teal!55,minimum height=1.22cm},
  direct/.style={->,semithick,draw=ink},use/.style={->,semithick,draw=teal}]
\node[anchor=west,text=ink,font=\bfseries\small] at (0,0)
  {(a) Training\quad Each verified prefix gets its own label};
\foreach \y/\prefix/\ranks/\num in {-.78/AEH/{1,2}/1,-1.83/BDH/{2,1}/2}{
 \node[pathbox] (a\num) at (1.98,\y)
   {$\mathrm{\prefix}\quad(\ranks,\mathbf{2})$};
 \node[teach] (b\num) at (7,\y)
   {Target CDF at $h\,\mathrm{\prefix}$};
 \node[teach] (c\num) at (12.15,\y)
   {$q^{(\num)}$\quad 33 target masses};
 \draw[direct] (a\num)--(b\num);
 \draw[direct] (b\num)--(c\num);
}
\draw[muted!30] (.15,-2.58)--(14.15,-2.58);
\node[anchor=west,text=teal,font=\bfseries\small] at (0,-3.02)
  {(b) Inference\quad Both prefixes read the same scores at depth four};
\node[online] (rep) at (2.16,-4.34) {Representative prefix\\[2pt]$\mathrm{ADH}\quad(1,1,\mathbf{2})$};
\node[online] (row) at (7,-4.34) {16 edge scores\\[2pt]for parent rank \textbf{2}};
\node[pathbox] (p) at (12.15,-3.82) {DP after $\mathrm{AEH}$};
\node[pathbox] (q) at (12.15,-4.86) {DP after $\mathrm{BDH}$};
\draw[use] (rep)--(row);
\draw[use] (row.east)--(9.65,-4.34)|-(p.west);
\draw[use] (9.65,-4.34)|-(q.west);
\fill[teal] (9.65,-4.34) circle (1.25pt);
\end{tikzpicture}
\caption{\bi{Training and inference for the same 16 candidates at position four. Letters denote tokens and tuples give their original draft ranks. Each label contains 16 candidate masses and 17 gap masses. At inference, the shared row scores only the next edges. The target verifies each selected path with its actual tokens.}{第四步的 16 个候选在训练与推理中的用法。字母表示 token，括号内是各步的原始草稿排名。每份训练标签含 16 个候选概率和 17 个间隙概率。推理时，两条路径只共用下一步的边分。主模型仍按入选路径上的实际 token 进行验证。}}\lab{fig:parents}
\end{figure}}

\newcommand{\pipelinefig}{%
\begin{figure}[htbp]\centering
\begin{tikzpicture}[x=1cm,y=1cm,font=\footnotesize,
 flow/.style={->,semithick,draw=muted},
 leaf/.style={circle,minimum size=4.9mm,inner sep=0pt,draw=ink!75,fill=white,text=ink},
 choice/.style={leaf,fill=teal,draw=teal,text=white}]
\foreach \x/\title/\sub in {2.05/Parallel draft/16 candidates per step,7.2/Sparse CDF scoring/Grouped by parent rank,12.48/Budgeted search/One possible tree}{
 \node[text=ink,font=\small\bfseries] at (\x,1.08){\title};
 \node[text=muted] at (\x,.63){\sub};
}
\foreach \y in {0,...,6}{
 \pgfmathtruncatemacro{\d}{\y+1}
 \node[anchor=east,text=muted,font=\scriptsize] at (.44,-.30*\y){\d};
 \foreach \r in {0,...,15}{
  \fill[ink!22,rounded corners=.4pt] (.58+.2*\r,-.30*\y-.102) rectangle ++(.17,.205);
 }
}
\foreach \r/\name in {0/1,1/2,2/3--16}{
 \node[font=\scriptsize,text=ink] at (5.98+1.22*\r,.29){\name};
 \foreach \y in {1,...,6}{
  \fill[teal!12] (5.42+1.22*\r,-.30*\y-.112) rectangle ++(1.12,.224);
  \foreach \c in {0,...,15}{
    \fill[teal!78] (5.453+1.22*\r+.066*\c,-.30*\y-.079) rectangle ++(.039,.158);
  }
 }
}
\fill[ink!10] (5.42,-.114) rectangle (8.98,.114);
\node[text=ink,font=\scriptsize] at (7.2,0){Shared root row};
\draw[flow] (4.08,-.86)--(5.15,-.86);
\draw[flow] (9.28,-.86)--(10.28,-.86);
\draw[ink!70,thick] (10.75,-.9)--(11.59,-.42)--(12.43,-.42)--(13.27,0)--(14.11,0);
\draw[ink!70,thick] (12.43,-.42)--(13.27,-.89);
\draw[ink!70,thick] (10.75,-.9)--(11.59,-1.48)--(12.43,-1.48);
\foreach \x/\y/\n in {11.59/-.42/A,12.43/-.42/B,13.27/0/C,14.11/0/D,13.27/-.89/E,11.59/-1.48/F,12.43/-1.48/G}{
 \node[choice] at (\x,\y){\n};
}
\node[leaf] at (10.75,-.9){$h$};
\foreach \x/\n in {2.05/{$7\times16=112$ entries},7.2/{$7\times3\times16=336$ slots},12.48/{7 nodes, 3 leaves}}{
 \node[text=ink] at (\x,-2.32){\n};
}
\end{tikzpicture}
\caption{\bi{One round of PA-Tree. Each step has a common shortlist. For each parent class, the sparse CDF and the draw yield 16 edge scores. The first step has only one parent, so the device replicates its row. The target verifies only the selected nodes with their actual ancestors.}{PA-Tree 的一轮选树。每一步的候选由所有分支共享，每类父状态根据稀疏 CDF 和采样点得到 16 个边分。第一步只有根节点，计算布局将这一行复制三份。主模型只验证最终选中的节点，并使用各节点的真实祖先。}}\lab{fig:pipeline}
\end{figure}}

\newcommand{\maintable}{%
\begin{table}[htbp]
\centering\small
\caption{\bi{Nine datasets, 3,030 requests. Changes are relative to the native chain of the same drafter. $L$ includes the extra target token. $\bar B$ counts only draft nodes. $V$ is measured in tokens/s per two-device replica. Changes use unrounded values. Native timings are from earlier runs.}{九集共 3,030 次请求。各项变化均相对同一骨干的原生单链，用未舍入值计算。接受长度 $L$ 含主模型补写，$\bar B$ 只计草稿节点。吞吐 $V$ 的单位为 token/s，每个副本使用两张卡。原生计时来自历史评测。}}\lab{tab:main}
\setlength{\tabcolsep}{3pt}
\begin{tabular*}{\linewidth}{@{\extracolsep{\fill}}lrrrrrrr@{}}
\toprule
\bi{Method}{方法} & $\bar B$ & $L$ & $\Delta L$ & \bi{$L$ change}{$L$ 增幅} & \bi{$\Delta$ rounds}{轮次变化} & $V$ & \bi{$V$ change}{$V$ 增幅}\\
\midrule
\multicolumn{8}{@{}l}{\textit{DSpine}}\\
\bi{Native}{原生单链} & 6.986 & 2.8676 & --- & --- & --- & 65.67 & ---\\
\bi{PA-Tree w/o tables}{PA-Tree 无表} & 6.992 & 3.2573 & +0.3897 & +13.59\% & $-11.96\%$ & 71.47 & +8.83\%\\
PA-Tree & 6.992 & \textbf{3.2833} & +0.4157 & +14.50\% & $-12.66\%$ & \textbf{71.89} & +9.48\%\\
\midrule
\multicolumn{8}{@{}l}{\textit{DFlash2}}\\
\bi{Native}{原生单链} & 6.986 & 2.8919 & --- & --- & --- & 68.28 & ---\\
\bi{PA-Tree w/o tables}{PA-Tree 无表} & 6.992 & 3.3322 & +0.4403 & +15.22\% & $-13.21\%$ & 73.66 & +7.89\%\\
PA-Tree & 6.992 & \textbf{3.3591} & +0.4672 & +16.15\% & $-13.91\%$ & \textbf{74.11} & +8.53\%\\
\bottomrule
\end{tabular*}
\end{table}}
\newcommand{\datasettable}{%
\begin{table}[htbp]
\centering\small
\caption{\bi{Tokens committed per round. $\Delta_{\rm nat}$ compares PA-Tree with its native chain. $\Delta_{\rm tab}$ compares PA-Tree with the same tree builder without calibration tables. Differences use unrounded values. The pooled row uses total token and round counts.}{分数据集的平均接受长度。$\Delta_{\rm nat}$ 为 PA-Tree 相对原生单链的增量，$\Delta_{\rm tab}$ 为 PA-Tree 相对无表版的增量。两项均用未舍入值计算。合计行按总 token 数与总轮次计算。}}\lab{tab:data}
\setlength{\tabcolsep}{2.5pt}
\begin{tabular*}{\linewidth}{@{\extracolsep{\fill}}lrrrrrrrrr@{}}
\toprule
 & &\multicolumn{4}{c}{DSpine}&\multicolumn{4}{c}{DFlash2}\\
\cmidrule(lr){3-6}\cmidrule(l){7-10}
\bi{Dataset}{数据集}&$N$&\bi{Native}{原生}&PA-Tree&$\Delta_{\rm nat}$&$\Delta_{\rm tab}$&\bi{Native}{原生}&PA-Tree&$\Delta_{\rm nat}$&$\Delta_{\rm tab}$\\
\midrule
GSM8K & 500 & 4.032 & \textbf{4.425} & +0.3923 & +0.0415 & 4.063 & \textbf{4.505} & +0.4423 & +0.0411 \\
MATH500 & 500 & 3.515 & \textbf{3.926} & +0.4105 & +0.0330 & 3.620 & \textbf{4.110} & +0.4899 & +0.0443 \\
AIME 2025 & 30 & 3.069 & \textbf{3.510} & +0.4407 & +0.0393 & 3.160 & \textbf{3.647} & +0.4873 & +0.0319 \\
MBPP & 256 & 3.164 & \textbf{3.619} & +0.4556 & +0.0444 & 3.179 & \textbf{3.697} & +0.5178 & +0.0389 \\
HumanEval & 164 & 3.085 & \textbf{3.549} & +0.4644 & +0.0302 & 3.111 & \textbf{3.637} & +0.5255 & +0.0311 \\
LiveCodeBench & 500 & 2.691 & \textbf{3.112} & +0.4211 & +0.0251 & 2.716 & \textbf{3.184} & +0.4683 & +0.0261 \\
MT-Bench & 80 & 2.630 & \textbf{3.010} & +0.3806 & +0.0147 & 2.679 & \textbf{3.128} & +0.4494 & +0.0232 \\
Alpaca & 500 & 2.677 & \textbf{3.034} & +0.3571 & +0.0183 & 2.734 & \textbf{3.149} & +0.4155 & +0.0203 \\
Arena-Hard v2 & 500 & 2.554 & \textbf{2.954} & +0.4002 & +0.0204 & 2.542 & \textbf{2.979} & +0.4365 & +0.0191 \\
\midrule
\bi{Pooled}{合计} & 3,030 & 2.868 & \textbf{3.283} & +0.4157 & +0.0260 & 2.892 & \textbf{3.359} & +0.4672 & +0.0269 \\
\bottomrule
\end{tabular*}
\end{table}}
\newcommand{\ablationtable}{%
\begin{table}[htbp]
\centering\small
\caption{\bi{Edge calibration. Top-1 uses 40 held-out prompts. $L$ counts tokens per round, including the extra target token, on 256 requests. $\Delta L$ is the change from the teacher-only row, computed before rounding.}{边分校准对照。局部首选准确率取自 40 条留出提示，接受长度 $L$ 取自 256 条在线请求，含主模型补写。$\Delta L$ 为相对仅用教师表的增量，用未舍入值计算。}}\lab{tab:abl}
\setlength{\tabcolsep}{3pt}
\begin{tabular*}{\linewidth}{@{\extracolsep{\fill}}lrrrrrr@{}}
\toprule
&\multicolumn{3}{c}{DSpine}&\multicolumn{3}{c}{DFlash2}\\
\cmidrule(lr){2-4}\cmidrule(l){5-7}
\bi{Calibration}{校准方法}&\bi{Local top-1}{局部准确率}&$L$&$\Delta L$&\bi{Local top-1}{局部准确率}&$L$&$\Delta L$\\
\midrule
\bi{Teacher only}{仅教师表} & 61.920\% & 3.3361 & --- & 64.168\% & 3.3990 & ---\\
\bi{Parent state}{父状态校准} & 62.277\% & \textbf{3.3530} & +0.0168 & \textbf{64.563\%} & \textbf{3.4135} & +0.0145\\
\bi{Draft confidence}{草稿置信度校准} & \textbf{62.293\%} & 3.3403 & +0.0042 & 64.495\% & 3.4007 & +0.0016\\
\bi{Return weighting}{后续收益加权} & 62.076\% & 3.3280 & $-0.0081$ & 64.309\% & 3.3899 & $-0.0091$\\
\bottomrule
\end{tabular*}
\end{table}}
\newcommand{\fittable}{%
\begin{table}[htbp]\centering\small
\caption{\bi{Parameters fitted for PA-Tree. The CPU time covers the two MLPs only and excludes generating and labeling the branches.}{PA-Tree 的拟合配置。CPU 耗时只计两个网络的训练，不含分支采集和主模型标注。}}\lab{tab:fit}
\setlength{\tabcolsep}{4pt}
\begin{tabular*}{\linewidth}{@{\extracolsep{\fill}}ll@{}}
\toprule
\bi{Component}{项目}&\bi{Setting}{配置}\\
\midrule
\bi{Token MLP}{候选网络} & $29\to48\to1$ \quad SiLU \quad \bi{1,489 parameters}{1,489 个参数}\\
\bi{Gap MLP}{间隙网络} & $16\to24\to1$ \quad SiLU \quad \bi{433 parameters}{433 个参数}\\
\bi{Training records}{训练记录} & DSpine 40,448,083 \quad DFlash2 37,710,130\\
\bi{Optimizer}{优化器} & AdamW \quad \bi{learning rate}{学习率} $1.5\times10^{-3}$\\
\bi{Batch and schedule}{批量与轮数} & \bi{512 records, 10 epochs}{每批 512 条，训练 10 轮}\\
\bi{Initialization}{初始化} & \bi{Zero output layers, model seed 791932}{输出层置零，模型种子 791932}\\
\bi{Shuffle seed and CPU time}{打乱种子与 CPU 耗时} & 1251 \quad 2\,h 17\,min 47\,s\\
\midrule
\bi{Teacher table}{教师表} & $64^3\to192^3$ \quad FP32 \quad 27\,MiB\\
\bi{Parent calibration}{父状态校准表} & $3\times 2\times 3\times 12=216$ \quad \bi{288 FP32 slots allocated}{分配 288 个 FP32 槽位}\\
\bottomrule
\end{tabular*}
\end{table}}

\newcommand{\featuretable}{%
\par\medskip\noindent
\begin{minipage}{\linewidth}
\small
\captionsetup{hypcap=false}\captionof{table}{\bi{Feature order at inference. Feature indices start at one. $\mathbf 0_k$ denotes $k$ zero entries retained by the implementation.}{推理时两个网络的输入顺序。维度从 1 开始编号，$\mathbf 0_k$ 表示实现中保留的 $k$ 个零值。}}\lab{tab:features}
\setlength{\tabcolsep}{4pt}
\begin{tabular*}{\linewidth}{@{\extracolsep{\fill}}lll@{}}
\toprule
\bi{Input}{输入维度} & \bi{Feature group}{特征类别} & \bi{Values in order}{按输入顺序排列的特征}\\
\midrule
$x_{1:8}$ & \bi{Draft scores and rank}{草稿分数与排名} & $1,\ d_0/6,\ r/15,\ 1/(r+1),\ \ell_r/8,\ \pi_r,\ \pi_0,\ (\ell_0-\ell_r)/8$\\
$x_{9:12}$ & \bi{Path and depth}{路径与深度} & $\rho,\ \rho\pi_r,\ \pi_r d_0/6,\ d_0r/90$\\
$x_{13:18}$ & \bi{Local repetition}{局部重复} & $c_1,\ I_{\rm last},\ I_{\rm path},\ c_2,\ c_3,\ c_4$\\
$x_{19:29}$ & \bi{Stop and history}{停止符与历史长度} & $\mathbf 0_5,\ I_{\rm stop},\ \min(|h|,96)/96,\ \mathbf 0_4$\\
\midrule
$z_{1:6}$ & \bi{Gap location}{间隙位置} & $\phi(a),\ \phi(b),\ \phi([b-a-1]_+),\ a/M,\ b/M,\ j/16$\\
$z_{7:16}$ & \bi{Mass and depth}{概率与深度} & $t,\ d_0/6,\ v_{\rm left},\ v_{\rm right},\ \mathbf 0_6$\\
\bottomrule
\end{tabular*}
\end{minipage}\par\medskip}

\newcommand{\prefixidentity}{%
\begin{equation}
 \mathbb E[C\mid h,T]=1+\sum_{v\in T}\Pr\!\left(Y_{1:d(v)}=\operatorname{path}(v)\mid h,T\right).
 \lab{eq:prefix}
\end{equation}}
\newcommand{\mass}{%
\begin{equation}
 s_i=\log v_i+4\tanh f(x_i),\qquad
 s^{\rm gap}_j=\log(t/m)+G(z_j).
 \lab{eq:logits}
\end{equation}}
\newcommand{\boundaries}{%
\begin{equation}
 L_i=g_0+\sum_{j=1}^{i-1}(p_j+g_j),\qquad H_i=L_i+p_i.
 \lab{eq:interval}
\end{equation}}
\newcommand{\loss}{%
\begin{equation}
 \mathcal L_{\rm row}
  =-\sum_{j=1}^{33} q_j\log \hat q_j
    +\frac{3}{33}\sum_{j=1}^{33}\left(\hat Q_j-Q_j\right)^2 .
 \lab{eq:loss}
\end{equation}}
\newcommand{\scores}{%
\begin{equation}
 c_i(u)=\sigma\!\left(\frac{H_i-u}{0.08}\right)-\sigma\!\left(\frac{L_i-u}{0.08}\right),
 \qquad b_{0,i}=(1-\alpha_d)p_i+\alpha_d c_i(u).
 \lab{eq:score}
\end{equation}}
\newcommand{\protectscore}{%
\begin{equation}
 w(v)=1.30^{d(v)-1}\!\prod_{i\in P(v)}e_i,\qquad
 a(v)=w(v)+\tfrac12\mathbf 1_{\rm main}(v)\,[R(v)-w(v)]_+ .
 \lab{eq:tree}
\end{equation}}
\newcommand{\recurrence}{%
\begin{equation}
 F_k(n,\ell)=\max\left\{F_{k-1}(n,\ell),\
 \max_{a,b}\left[F_{k-1}(n-a,\ell-b)+V_k(a,b)\right]\right\}.
 \lab{eq:dp}
\end{equation}}
\newcommand{\metrics}{%
\begin{equation}
 L=\frac{\sum_i G_i-N}{\sum_i R_i},\qquad
 \bar B=\frac{\sum_i M_i}{\sum_i R_i},\qquad
 V=\frac{\sum_i G_i}{\sum_i T_i}.
 \lab{eq:metrics}
\end{equation}}
\newcommand{\weights}{%
\begin{equation}
 z_i=\sqrt{\max(r_i,10^{-6})},\qquad
 \omega_i=\frac{z_i}{\sum_{k\in A_i}z_k},\qquad
 \mathcal L_{\mathcal B}=
 \frac{\sum_{i\in\mathcal B}\omega_i\mathcal L_{{\rm row},i}}{\sum_{i\in\mathcal B}\omega_i}.
 \lab{eq:weights}
\end{equation}}

\newcommand{\timeidentity}{%
\begin{equation}
 \frac{V_{\rm PA}}{V_{\rm native}}
 =\frac{L_{\rm PA}}{L_{\rm native}}
  \frac{\bar t_{\rm native}}{\bar t_{\rm PA}} .
 \lab{eq:time}
\end{equation}}

\begin{document}
\cnfalse
\pdfbookmark[0]{English}{version-en}
\heading
\begin{abstract}
In inverse transform sampling, a token's probability gives the width of its sampling interval but leaves its location unknown. Even an accurate estimate of that probability can therefore lead a drafter to favor the wrong branch. We present PA-Tree, which predicts the target model's sampling intervals by distilling its cumulative distribution function (CDF) over a sparse set of candidates. We partition the target vocabulary into 16 candidate tokens and 17 gaps in token ID order, then fit both the probability masses and their cumulative sums. At inference, PA-Tree scores branches by where the target's random draws fall relative to the predicted intervals. A dynamic program allocates verification nodes using these scores. We evaluate Qwen3.8-27B on 3,030 requests across nine datasets with a budget of seven draft nodes. Relative to the native chains of DSpine and DFlash2, PA-Tree increases tokens committed per round by 14.50\% and 16.15\%, cutting verification rounds by 12.66\% and 13.91\%, respectively. Throughput per replica is 9.48\% and 8.53\% higher than in earlier native runs with the same inputs and seeds.
\end{abstract}

\section{Introduction}
Speculative decoding lets a target model verify several draft tokens in one pass~\cite{spec}. Parallel drafters such as DSpine and DFlash2~\cite{spine,df} propose tokens for several future positions at once. Retaining 16 candidates at each of seven positions gives 112 entries. If the target can verify only seven draft nodes, which candidates should occupy them?

Figure~\numref{fig:chain} illustrates the choice. The draft chain proposes A B C D E F G, but the target samples E after A B. The chain contains E only after D, so computation beyond the mismatch cannot be reused. Giving E a branch after A B lets the target produce X in the same round. That branch costs a slot. If the target follows the original chain to the end, the shorter main path may require another round.

\chainfig

How can we tell whether the target will sample C or E after A B? Prior work uses shared random noise to guide pruning~\cite{pando}. With inverse transform sampling, we can draw the uniform random number for this position in advance. To predict which interval contains the draw, we also need to know where each interval starts. Even exact probabilities for every candidate leave the placement of the omitted mass unknown.

\paragraph{Sparse CDF distillation.}
We sort 16 candidates by vocabulary ID. To recover their intervals, we need only their probabilities and the mass in each of the 17 gaps between and around them. We derive these 33 masses from the full target distribution and train two small networks to fit the masses and their cumulative sums. At tree construction time, the networks use only draft candidates and history features.

\paragraph{Calibrating hits for a given draw.}
Boundary errors can change the predicted outcome, particularly near an endpoint. We use target intervals to estimate hit rates as a function of predicted width, midpoint and draw. A second table corrects systematic errors by parent rank, depth, candidate rank and edge score.

\paragraph{Sharing parent states during tree construction.}
We group paths into three classes by the previous token's draft rank and score representative histories in parallel. A dynamic program reuses those scores to trade off extending the main path against branching. The target still verifies the actual tokens on each path.

\section{Prefix coverage under a fixed budget}
\subsection{How branching changes the length of a round}
Let $h$ denote the committed history. Each non-root node $v$ represents a sequence $\operatorname{path}(v)$ of length $d(v)$ starting at $h$. The drafter proposes $K=16$ tokens at each of $D=7$ positions. Ignoring stop tokens, these entries define $16^7$ possible paths. The target verifies at most $B=7$ non-root nodes. Write $T$ for the set of selected non-root nodes. It must contain all non-root ancestors of each member. Shared prefixes count once. The tree has at most $J=3$ leaves, and a stop token cannot have children.

In Figure~\numref{fig:chain}, the continuation A B E X matches two prefixes in the chain (A and AB) and three in the tree (A, AB and ABE). The target supplies one additional token in either case, giving three and four committed tokens, respectively.

Let $Y$ be the target continuation from $h$ under draws $U$ indexed by absolute output position. Ignore stopping and length limits for now. A node $v$ contributes one token exactly when the first $d(v)$ tokens of $Y$ match the entire path to $v$. Summing these indicators and adding the extra target token gives the number $C$ committed in the round. Taking a conditional expectation yields
\prefixidentity
At most one node matches at each depth. Equation~(\numref{eq:prefix}) requires no independence between nodes. We condition on $T$ because observing the selected tree reveals information about the draws shared with $Y$. The target distributions are unavailable at selection time, motivating the surrogate in Section~\numref{sec:search}.

\subsection{Why a probability does not locate a sampling interval}
The target accumulates probabilities in token ID order. The mass of a token determines the width of its interval. All preceding tokens together determine its left endpoint. In Figure~\numref{fig:cdf}, B has probability 0.21 in both distributions. A draw of $u=0.64$ selects B in the estimated interval $[0.53,0.74)$ but misses it in the target interval $[0.66,0.87)$.

\gapfig

A single probability for all omitted tokens cannot distinguish the two rows. We call the vocabulary ranges between consecutive candidates and on either side of the shortlist \emph{gaps}. Only the total mass within each gap matters for locating candidate intervals. If the draw lands in a gap, the target determines which token to emit.

\section{From a sparse CDF to a verification tree}\lab{sec:search}
Figure~\numref{fig:pipeline} shows one round. A single draft pass supplies candidates for seven positions. An edge appends a candidate to a prefix. The distilled networks predict candidate intervals for all parent states in parallel. We score edges by comparing these intervals with the draw at each position. A dynamic program then selects the branches for target verification.

\pipelinefig

\subsection{Sharing edge scores by parent rank}\lab{sec:parents}
We take the top 16 candidates from the draft output layer before native sequential correction. The same candidate can have a different target probability after each prefix. To avoid scoring every prefix separately, we group parents by the preceding token's original draft rank. Ranks one and two each form a group. Rank three represents ranks three through sixteen. Earlier positions use their respective first choices.

The first position has only the root, so $(1+6\times3)\times16=304$ edge scores suffice. Replicating the root row three times gives a fixed layout of $7\times3\times16=336$ candidate slots and $7\times3\times17=357$ gap slots per round.

Suppose the top two tokens at the first three positions are $(\mathrm{A},\mathrm{B})$, $(\mathrm{D},\mathrm{E})$ and $(\mathrm{G},\mathrm{H})$, respectively. Starting from the same history, AEH and BDH share the fourth-position shortlist. If both prefixes were verified during collection, the target supplies separate distributions conditioned on $h\,\mathrm{AEH}$ and $h\,\mathrm{BDH}$. A candidate can receive different probabilities under the two labels even though both prefixes end in H (Figure~\numref{fig:parents}).

\parentfig

At inference, the scorer computes the three rows of outgoing scores in parallel before tree search. Since H ranks second at position three, both prefixes read the 16 scores in the second row. The scorer computed that row using ADH, where A and D are the first choices at the first two positions. The dynamic program (DP) retains each path's accumulated score. If it selects J after AEH, the target sees $h\,\mathrm{AEHJ}$. ADH serves only to estimate the value of the branch. Search also tracks whether a prefix has followed the first choice at every step, so it can protect the main path.

\subsection{Reconstructing intervals from token and gap masses}
We divide the 16 draft logits at each position by a drafter-specific temperature $\tau$ and apply log-softmax over the shortlist. A frozen auxiliary head, OTHER, uses these scores and the draft position to supply one logit for all omitted tokens. Normalizing the 17 entries together gives initial candidate probabilities $v_i$ and total omitted mass $t$. We then sort by vocabulary ID, retaining the original draft ranks. We distribute $t$ uniformly over the $m$ nonempty gaps and adjust the log weights with two networks,
\mass
where $x_i$ includes rank, draft score differences, depth, parent-path features and local match counts. For each candidate, we count matching one- through four-grams ending in that candidate in the last 96 committed tokens. We transform each count $c$ to $\log(1+c)$. These counts are local to the request and require no learned memory. The gap features $z_j$ include endpoint IDs, gap size, adjacent probabilities and depth.

After masking empty gaps, we apply a single softmax over the 33 entries. Write the resulting masses in ID order as $(g_0,p_1,g_1,\ldots,p_{16},g_{16})$. Candidate $i$ occupies $[L_i,H_i)$, where
\boundaries

\subsection{From sampling intervals to edge scores}
All prefixes at the same absolute output position share one uniform draw $u$. A small error in either boundary can flip a binary interval test. We smooth the two boundaries with the logistic function $\sigma$ and mix the resulting score with the candidate mass,
\scores
where $\alpha_d$ is 0.85 at depth one, 0.65 at depths two through four and zero thereafter. Suppose B in Figure~\numref{fig:cdf} is at depth two. Its estimated interval gives $c_i(0.64)\approx0.5755$ and a score of $0.35\times0.21+0.65\times0.5755\approx0.448$. Shifting the interval to its true location without changing its width would lower the score to $0.323$. Only the estimate is available during tree construction. The target samples from its own distribution.

Let $e_i$ denote the edge score used in the search. The variant without tables uses $e_i=b_{0,i}$ throughout. The full method keeps this score at the first position and applies a teacher table followed by parent calibration from the second position onward (Section~\numref{sec:calib}). Both variants use the same candidate generation rule and dynamic program. Outgoing scores need not sum to one.

\subsection{Allocating nodes and leaves}
Let $P(v)$ be the edges on the path to $v$, and $R(v)$ the product of the top-ranked draft probabilities after temperature scaling and normalization within each shortlist through depth $d(v)$. The main path always takes the original first choice. Define the value of a node by
\protectscore
We maximize $\sum_{v\in T}a(v)$ over feasible trees. Multiplying edge scores tends to penalize longer paths. We offset this effect with a factor of 1.30 per additional level. If $w(v)$ falls below $R(v)$ on the main path, we restore half the difference, with $[x]_+=\max(x,0)$. The depth factor, the main-path adjustment and unnormalized scores allow $a(v)$ to exceed one. It ranks allocations and cannot be interpreted as the hit probability in Eq.~(\numref{eq:prefix}).

Suppose we keep the first six nodes of the chain in Figure~\numref{fig:chain}. The last slot can extend ABCDEF to ABCDEFG or branch at AB to form ABE. Six terms cancel, leaving a comparison between $a(\mathrm{ABCDEFG})$ and $a(\mathrm{ABE})$. With more slots available, either choice may admit further extensions, whose values must also enter the comparison.

With $r$ output positions remaining, the round uses $B_t=\min(7,r)$ draft nodes. We work backward from depth $B_t$. At a fixed depth and parent state, let $F_k(n,\ell)$ be the best score of a forest using exactly $n$ nodes and $\ell$ leaves among the first $k$ possible children. The empty forest scores zero and unreachable entries have value $-\infty$. Let $V_k(a,b)$ be the best score of a branch rooted at child $k$, including its descendants, with $a$ nodes and $b$ leaves. We can skip that child or include the branch,
\recurrence
where the inner maximum ranges over feasible $1\le a\le n$ and $1\le b\le\ell$. A child selected alone consumes $(1,1)$. If it has descendants, it adds one node to their total while leaving their leaf count unchanged. Stop tokens are leaves. The root returns $\max_{1\le\ell\le3}F_{16}(B_t,\ell)$. In Figure~\numref{fig:chain}, the subtree under A costs $(5,2)$ and the one under F costs $(2,1)$. Sharing A and B across two paths brings the total to $(7,3)$.

\paragraph{Scope of optimality.}
Once a path departs from the main path, none of its descendants receives the additive correction. Two such prefixes reaching the same compressed state therefore scale all continuation scores by the same nonnegative factor within each prefix. We can store relative scores for that state. The main path has a unique prefix at each depth, so its scores can be stored in absolute units. Replacing one branch with a better branch of the same size and leaf count preserves feasibility for every sibling. Induction on the remaining depth gives optimality for Eq.~(\numref{eq:tree}) with fixed scores and states. It gives no guarantee of optimal acceptance length.

\subsection{Verification and execution}
Each node attends to the committed prefix, its actual ancestors and itself. Position indices increase along each branch. We commit each target sample. On a match we follow the corresponding child and read the next distribution already computed by verification. On a miss we end the round. A stop token or the output cap ends generation immediately, without another token. Only the committed path remains in the cache. Unused draws retain their absolute indices.

Suppose tree verification and sequential sampling use the same conditional distributions, vocabulary order, boundary conventions and stopping rules. Fix any draw sequence. If the first $j$ tokens agree, both executions apply the same draw to the same distribution at position $j+1$, so the next token also agrees. This induction permits the tree to depend on future draws. Resampling a draw used for selection after a miss would invalidate the argument. Different kernel schedules can introduce finite-precision discrepancies in practice.

On Ascend, the device writes 112 candidate IDs, seven first-choice probabilities and 336 scores to pinned host memory. These 455 FP32 entries take 1,820 bytes. Host C++ code applies parent calibration in the original draft rank order and solves the allocation problem. With $S$ rank classes, merging costs $O(D(S+1)KB^2J^2)$ in the worst case, excluding sorting. The implementation retains adjacent depths and packs up to seven node codes into a 64-bit word.

\FloatBarrier
\section{Sparse CDF distillation and offline calibration}\lab{sec:calib}
Distillation asks where the target's sampling intervals lie. Calibration asks how often a candidate is selected given the predicted interval and the draw. We train two networks on target distributions from verified branches and fit two calibration tables on separate data. The table-free variant retains both networks. All parameters remain fixed at inference.

\subsection{Collecting labels on draft branches}
We call the start of a draft block an anchor. Each frozen drafter replays the same 26,283 saved responses. At each anchor an earlier CDF policy builds a tree without memory reranking. Collection also runs the native sequential path to shorten the budget at a stop token. Its corrected scores never enter the estimator.

Each root and each verified parent with a remaining prediction position contributes one record. This includes branches that diverge from the saved response. Between anchors, the history advances along the saved response. Pooling the two drafters gives 78,158,213 records, reused for all ten training epochs.

\fitfig

For each actual parent, we compute the full target CDF in FP32 and read its values immediately before and after each draft token in vocabulary ID order. Their difference gives the token mass. The increase from just after one candidate to just before the next gives the intervening gap mass. All 33 labels remain available even when the target samples outside the shortlist. We keep the collected trajectories fixed throughout training.

\subsection{Fitting probability masses and interval boundaries}
We interleave gaps and tokens as in Equation~(\numref{eq:interval}). Let $q_j$ and $\hat q_j$ denote the target and predicted masses of bin $j$, with cumulative sums $Q_j$ and $\hat Q_j$. Candidate $i$ then has predicted interval $[\hat Q_{2i-1},\hat Q_{2i})$. The loss for one record is
\loss
The first term is soft cross-entropy. The second penalizes misplaced boundaries directly. In Figure~\numref{fig:cdf}, both endpoints of B are off by 0.13, so each contributes to this term. The two drafters share the token and gap networks. Training updates only their 1,922 parameters. We weight records by a function of the probability that the target reaches the parent (Appendix~\numref{sec:fit}).

\subsection{Estimating hit rates with a teacher table}
Two candidates with the same estimated mass can differ in how close the draw lies to a boundary. Our first table estimates the hit rate from the square root of the predicted width, the interval midpoint and $u$. To simulate interval errors offline, we mix teacher distributions over alternative parents. A draw bin receives a label equal to the fraction covered by the true conditional interval. An overlap of 0.015 in a bin of width 0.02 gives a label of 0.75.

We sample 35,328 positions from Open-PerfectBlend responses generated with thinking disabled. Half are uniform and the remainder favor positions where the preceding target top-two logit gap is below 1.5. We aggregate the labels by parent weight on a $64^3$ grid and interpolate to $192^3$ offline. The table stores no token IDs. From depth two onward, we average a valid lookup with $b_{0,i}$ and fall back to $b_{0,i}$ otherwise. Call the result $b_i$. This lookup can use the draw even at depths five through seven.

\subsection{Calibrating edge scores by parent state}
The teacher table sees only the interval and the draw. At a given score, an edge following the top draft choice may have a different hit rate from one following a lower-ranked token. The second table estimates this difference from reference sequences. We include a position only if all preceding reference tokens in the block are present in their respective shortlists. When the current target is missing, every candidate records a miss. We group observations by parent rank class, depth band (1--3 or 4--7), current rank class and one of 12 equal-width bins of $b_i$. For a cell with $H$ hits and score sum $S$, the multiplier is
\[
 \gamma=\operatorname{clip}\!\left(\frac{H+30}{S+30},\,0.55,\,1.65\right).
\]
If scores sum to more than the observed hit count, the multiplier falls below one. Adding 30 shrinks the correction in sparse cells. Depth one uses the first parent class during fitting but uses $e_i=b_{0,i}$ at inference. Later edges receive $e_i=\gamma b_i$.

\FloatBarrier
\section{Experiments}
\subsection{Protocol}
The nine datasets contain 3,030 requests with 3,029 distinct input token sequences. Two MBPP requests have identical inputs but different seeds. We retain both and use only the first turn of MT-Bench. To limit the cost of ablations, we sampled 256 requests in proportion to dataset size. We used this subset to select the calibration rule and assess sensitivity to sampling seeds. The main comparisons use all 3,030 requests, including this subset.

The target is Qwen3.8-27B with thinking enabled, sampling temperature 1 and a limit of 2,048 output tokens including reasoning. All methods use the same sampler and seed for a given request. Each replica runs the drafter on one Ascend device and the target on another. Timings cover prefill and decoding. Warm-up requests run separately.

\paragraph{Comparisons.}
The native chain retains each drafter's own correction head and path selector. PA-Tree builds a tree from the candidates before correction, bypassing the native sequential head at inference. The variant without tables retains the trained CDF estimator, the OTHER head and the same dynamic program. Comparing with the native chain measures the full replacement. Comparing with the variant without tables isolates the joint contribution of the two tables.

\paragraph{Metrics.}
For request $i$, let $G_i,R_i,M_i,T_i$ be the generated token count, verification rounds, actual draft node count and elapsed seconds. We pool counts over $N$ requests to obtain acceptance length $L$, draft nodes per round $\bar B$ and throughput per replica $V$,
\metrics
where subtracting $N$ in $L$ removes one prefill token per request. $L$ counts any extra token emitted by the target and weights all verification rounds equally. The denominator of $V$ sums request times, so $V$ does not measure aggregate throughput under concurrent serving.

We estimate 95\% confidence intervals for differences in acceptance length using 2,000 paired bootstrap samples of requests. We resample the same indices for each method, recompute the difference from pooled counts and take the 2.5th and 97.5th percentiles.

\maintable

\subsection{Acceptance length and verification rounds at a fixed budget}
Can PA-Tree produce the same output in fewer rounds under a seven-node budget? Within each drafter, output hashes match for every paired request in Table~\numref{tab:main}. The native chains verify 6.986 draft nodes per round on average and PA-Tree verifies 6.992. PA-Tree commits 0.4157 more tokens per round than the native DSpine chain and 0.4672 more than the native DFlash2 chain. The respective 95\% intervals are $[0.4122,0.4191]$ and $[0.4627,0.4713]$. With identical outputs, the reduction in rounds follows directly from $1-L_{\rm native}/L_{\rm PA}$, giving 12.66\% and 13.91\%.

\datasettable

PA-Tree commits more tokens per round than the corresponding native chain on each of the nine datasets (Table~\numref{tab:data}). Both drafters gain the most on HumanEval, with 0.4644 additional tokens per round for DSpine and 0.5255 for DFlash2. The smallest gains occur on Alpaca, at 0.3571 and 0.4155, respectively.

\subsection{Marginal contribution of the calibration tables}
To measure the joint contribution of the two tables, we hold candidate generation and tree search fixed. Without the tables, DSpine and DFlash2 retain 93.8\% and 94.2\% of the respective gains in acceptance length over their native chains. Adding both tables yields another 0.0260 tokens per round on DSpine (95\% interval $[0.0246,0.0274]$) and 0.0269 on DFlash2 ($[0.0254,0.0283]$).

For each drafter the mean increment from calibration is positive on all nine datasets (Table~\numref{tab:data}). DSpine gains 0.0444 tokens per round on MBPP and 0.0147 on MT-Bench. These means need not hold for every request, and the smallest dataset contains only 30 requests.

To assess sensitivity to sampling seeds, we held the 256 development requests fixed and varied only the seeds. Across three seed schedules, the gains over the table-free variant remained positive for both drafters. They were 0.0285, 0.0291 and 0.0278 for DSpine and 0.0309, 0.0317 and 0.0290 for DFlash2. Appendix~\numref{sec:fit} reports the incremental gains on all nine datasets. Appendix~\numref{sec:abl} explains the choice of parent-state calibration.

\subsection{From fewer rounds to higher throughput}
DFlash2 gains more in acceptance length but less in throughput. To explain the difference, define $\bar t=\sum_i T_i/\sum_i R_i$, which spreads prefill time over verification rounds. For matched outputs,
\timeidentity
Including amortized prefill, mean time per round rose by 4.58\% for DSpine and 7.02\% for DFlash2 relative to their native chains. This larger cost per round limited the throughput gain for DFlash2 to 8.53\%, compared with 9.48\% for DSpine. Native timings come from earlier paired runs, so changes in system conditions may affect these comparisons. Aggregate times cannot separate search, synchronization and verification costs.

We alternated which PA-Tree variant ran first across requests in the nine-dataset evaluation. Throughput with both tables exceeded that without tables by 0.59\% for DSpine and 0.60\% for DFlash2. We lack repeated timings to assess whether these small differences persist.

\FloatBarrier
\section{Related work}
\paragraph{Building a verification tree.}
Sequoia optimizes tree structure by dynamic programming~\cite{seq}. DDTree builds trees from parallel drafts~\cite{dd}, and CAST models the cost of verification~\cite{cast}. DARTree and PCTree model dependencies along a branch~\cite{dart,pc}. In PA-Tree, each dynamic programming state records a budget and a compact description of the parent path. The rank of the last token selects a row of outgoing scores. One additional flag determines whether main-path protection still applies. Many prefixes at the same depth can therefore reuse a small set of states.

\paragraph{Sampling draws.}
Prior work also exploits randomness available before verification. Pando and DICE use Gumbel noise to guide pruning~\cite{pando,dice}. Zero Entropy Speculative Decoding conditions drafting on fixed random bits~\cite{zero}. PA-Tree uses one uniform draw per position and estimates where it falls relative to the candidate boundaries. Branches at the same position share a draw but can predict different intervals.

\paragraph{Supervision for distillation.}
GRAFT distills target preferences over edges, with one objective normalizing over candidate children~\cite{graft}. Normalization over candidates gives identical labels for the two rows of Figure~\numref{fig:cdf}. By also distilling gap masses, PA-Tree assigns them different interval boundaries.

\section{Conclusion and limitations}
Given a short draft list, PA-Tree predicts the target model's sampling intervals through sparse CDF distillation. Estimating the mass in each gap lets the tree builder judge which branches are likely to match a given draw. Sharing scores by parent state lets it compare these branches after one draft pass.

Across nine datasets, DSpine and DFlash2 committed an additional 0.4157 and 0.4672 tokens per round over their native chains. Acceptance length rose by 14.50\% and 16.15\%, and verification rounds fell by 12.66\% and 13.91\%, respectively. Higher mean time per round, including amortized prefill, offset part of the savings. Throughput per replica increased by 9.48\% and 8.53\% relative to historical native measurements.

\paragraph{Contribution of calibration.}
Removing both tables preserved about 94\% of the acceptance gain. Adding them back yielded another 0.0260 tokens per round for DSpine and 0.0269 for DFlash2. The table-free variant still uses the sparse CDF networks and changes both scoring and verification topology relative to the native chain. The comparison isolates the combined increment from the tables but cannot separate the contributions of gap distillation, draw-aware scoring and tree topology.

\paragraph{Limitations.}
Gap mass helps locate candidates but cannot recover a missing token. Sharing scores by parent rank can misvalue branches when earlier choices change the continuation distribution. Both drafters contributed distillation records. Online tests used one target and one sampler. Transfer to unseen drafters, different vocabulary orders and high-concurrency serving remains untested. We also lack matched-budget comparisons with other published tree builders.
\clearpage
\renewcommand{\thesection}{\Alph{section}}\setcounter{section}{0}
\section{Fitting and reproducibility details}\lab{sec:fit}
\fittable

\paragraph{Draft scores and target draws.}
We fit one temperature per drafter using first-step probes from a 64-request development set. On each probe we normalize the target logits over the 16 tokens proposed by the drafter and minimize cross-entropy from this distribution to the temperature-scaled draft distribution. All seven steps share the fitted temperature (1.490752 for DSpine and 1.353506 for DFlash2). The target temperature stays at 1. A generator seeded for each request produces integers $k\in\{0,\ldots,2^{23}-1\}$, with draws $u=(k+0.5)/2^{23}$ indexed by absolute output position. We accumulate full-vocabulary probabilities in FP32 and choose the first token whose cumulative mass strictly exceeds $u$ times the final cumulative mass.

\paragraph{Training weights.}

Let $r_i$ be the product of target conditional probabilities on the path to the parent, with root value one. Let $A_i$ be the records from the same anchor and $\mathcal B$ a minibatch. We normalize within anchors before shuffling and take a weighted mean within each minibatch,
\weights
where the square root gives rare branches more weight than direct weighting by $r_i$. The target, draft backbones, output projections and OTHER head stay frozen. Both tables are fitted separately offline and remain fixed at inference.

\oneround

\paragraph{Additional gain from parent-state calibration on nine datasets.}
With no tables, the teacher table alone and both tables, acceptance length rose from 3.2573 to 3.2671 to 3.2833 for DSpine and from 3.3322 to 3.3438 to 3.3591 for DFlash2. Relative to the earlier teacher-only run, parent-state calibration added 0.0162 and 0.0153 tokens per round, with paired 95\% intervals of $[0.0149,0.0175]$ and $[0.0139,0.0165]$. Output hashes matched, although round boundaries and candidate branches could differ.

\paragraph{Inputs to the two networks.}
Table~\numref{tab:features} uses zero-based indices for depth $d_0=d-1$, draft rank $r$, and gap $j$. Before adding OTHER, the shortlist probability is $\pi_r$ and $\ell_r=\log \pi_r$ in this table. The mean zero-based draft rank along the representative prefix divided by 16 is $\rho$, with root value zero.

\featuretable

For the candidate appended to the preceding $n-1$ tokens, $c_n$ is $\log(1+\text{count})$ in the last 96 committed tokens. The preceding tokens come from the representative path and, if needed, the committed history. The indicators flag repetition of the last token, repetition anywhere in the current draft prefix, and stop tokens.

For a gap, $a,b$ are the adjacent token IDs. We use 0 and $M=250{,}000$ as feature sentinels at the outer boundaries, set missing neighbor probabilities to zero, and define $\phi(x)=\log(1+x)/13$. The sentinels scale features only. Empty gaps are masked using the vocabulary boundaries. Before taking logarithms in Eq.~(\numref{eq:logits}), we floor $v_i$ and $t$ at $10^{-8}$.

\paragraph{Tie handling.}
At each state we process children in descending edge score, breaking ties by original draft rank. A cell changes only on strict improvement. For equal root scores we choose fewer leaves.

\paragraph{Use of software.}OpenAI Codex assisted with experimental scripts, analysis of run logs, drafting, translation and typesetting.

\clearpage
\section{Effect of edge calibration on tree acceptance length}\lab{sec:abl}
Which correction to the teacher table yields the longest prefix? We tested each of three corrections against PA-Tree with the teacher table alone. We chose parent-state calibration because it gave the highest online acceptance length for both drafters.

\paragraph{Three alternatives.} All three rules keep the search algorithm and seven-node budget fixed. They adjust edge scores at depths two through seven.

\emph{Parent-state calibration} groups edges by the preceding token's draft rank and compares observed hits with the sum of scores in each group.

\emph{Draft confidence} replaces parent rank with four equal-width bins of the top draft probability.

\emph{Return weighting} keeps the parent groups. Each hit earns one plus the number of consecutive matches that follow under the original greedy scores. We divide total return by the group's hit count times the mean return in its depth band, adding 50 to both terms. All multipliers lie in $[0.55,1.65]$.

\paragraph{Local and online metrics.} We split 160 Open-PerfectBlend prompts into 120 for fitting and 40 for diagnostics, all disjoint from online evaluation. With thinking off and a 384-token limit, the two drafters yielded 18,822 fitting and 6,592 diagnostic windows of seven steps each.

Local top-1 accuracy measures how often the top-scoring candidate matches the reference along the reference path. A position counts if every earlier reference token in the window was in its respective top 16. A missing current token counts as a miss. Online, we verified whole trees with thinking enabled. All variants used the same 256 requests and seeds, with matching output hashes per drafter and about 6.99 draft nodes per round.

\ablationtable

\paragraph{Why select by online acceptance length?}
Local accuracy measures one choice. Acceptance length also reflects branch coverage. In Table~\numref{tab:abl}, parent-state calibration added 0.0168 tokens per round for DSpine and 0.0145 for DFlash2. Draft confidence led on DSpine in local accuracy (62.293\%) but added only 0.0042 tokens per round. Return weighting improved local accuracy on both drafters yet reduced acceptance length by 0.0081 and 0.0091, respectively.

The length of a greedy continuation does not capture the value of allocating a node to a sibling branch. This may explain the result for return weighting. Different prompts and generation settings could also contribute.

\clearpage\phantomsection

\addcontentsline{toc}{section}{\refname}\begin{thebibliography}{99}
\small\setlength{\itemsep}{4pt}
\bibitem{spec} Yaniv Leviathan, Matan Kalman, and Yossi Matias. Fast Inference from Transformers via Speculative Decoding. \href{https://arxiv.org/abs/2211.17192}{arXiv:2211.17192}, 2022.
\bibitem{spine} Haohui Zhang, Keyu Chen, Haocheng Sun, Weibo Gu, Ruizhi Qiao, Xing Sun, and Bo Jiang. Draft in Parallel, Condition Through Depth: Adjacent Causal Injection for Speculative Decoding. \href{https://arxiv.org/abs/2609.36173}{arXiv:2609.36173}, 2026.
\bibitem{df} Inco AI. DFlash 2: Keep Drafting Parallel. \href{https://inco.ai/blog/dflash2/}{Technical report}, 2026.
\bibitem{seq} Zhuoming Chen, Avner May, Ruslan Svirschevski, Yuhsun Huang, Max Ryabinin, Zhihao Jia, and Beidi Chen. Sequoia: Scalable, Robust, and Hardware-aware Speculative Decoding. \href{https://arxiv.org/abs/2402.12374}{arXiv:2402.12374}, 2024.
\bibitem{dd} Liran Ringel and Yaniv Romano. Accelerating Speculative Decoding with Block Diffusion Draft Trees. \href{https://arxiv.org/abs/2604.12989}{arXiv:2604.12989}, 2026.
\bibitem{cast} Jungseob Lee and Sugyeong Eo. CAST: Cost-Aware Speculative Trees from One-Pass Block Drafters. \href{https://arxiv.org/abs/2610.00321}{arXiv:2610.00321}, 2026.
\bibitem{dart} Tianyi Li, Yaxin Luo, Xinyi Shang, and Zhiqiang Shen. DARTree: Speculative Diffusion Decoding with Autoregressive Draft Trees. \href{https://arxiv.org/abs/2608.13524}{arXiv:2608.13524}, 2026.
\bibitem{pc} Zixian Li, Tong Li, Chi Xie, Xiaohui Song, and Haonan Lu. From Chains to Trees: Parent-Conditioned Drafting for Semi-Autoregressive Speculative Decoding. \href{https://arxiv.org/abs/2608.02123}{arXiv:2608.02123}, 2026.
\bibitem{pando} Joren Dumoulin, Hyoukjun Kwon, Subhankar Pal, Steven Li, Vignesh Vivekraja, and Marian Verhelst. Pando: Noise-Coupled Parallel Draft Trees for Efficient Edge Speculative Decoding. \href{https://arxiv.org/abs/2611.32269}{arXiv:2611.32269}, 2026.
\bibitem{dice} Guanning Zeng and Andrea Zanette. Speculative Decoding Is Less Speculative Than You Think. \href{https://arxiv.org/abs/2611.27891}{arXiv:2611.27891}, 2026.
\bibitem{zero} Morris Yau, Chris Re, and Percy Liang. Zero Entropy Speculative Decoding. \href{https://arxiv.org/abs/2612.25280}{arXiv:2612.25280}, 2026.
\bibitem{graft} Xuming Ye, Zeming Ma, Runjie Yu, Yuan Liu, Tianle Li, Shuhan Bai, Jian Zhou, and Fei Wu. GRAFT: Adaptive DLM-Based Draft Tree Construction with Target-Distilled Edge Scoring. \href{https://arxiv.org/abs/2608.20375}{arXiv:2608.20375}, 2026.
\end{thebibliography}
\end{document}